\documentclass[pdflatex,sn-mathphys-num]{sn-jnl}

\usepackage{graphicx}
\usepackage{multirow}
\usepackage{amsmath,amssymb,amsfonts}
\usepackage{booktabs}
\usepackage{xcolor}

\DeclareRobustCommand{\dsname}{EgoTHA}
\makeatletter
\newsavebox{\fitwidthbox}
\newcommand{\fitwidth}[1]{%
  \begingroup
  \ifcsname TPTsav@tabular\endcsname
    \expandafter\let\expandafter\tabular\csname TPTsav@tabular\endcsname
    \expandafter\let\expandafter\endtabular\csname TPTsav@endtabular\endcsname
  \fi
  \begin{lrbox}{\fitwidthbox}#1\end{lrbox}%
  \ifdim\wd\fitwidthbox>\linewidth
    \hsize\linewidth
  \else
    \hsize\wd\fitwidthbox
  \fi
  \@parboxrestore
  \ifx\TPT@docapt\@undefined\else
    \TPT@docapt\vskip.2\baselineskip
  \fi
  \par
  \ifdim\wd\fitwidthbox>\linewidth
    \resizebox{\linewidth}{!}{\usebox{\fitwidthbox}}%
  \else
    \usebox{\fitwidthbox}%
  \fi
  \endgroup}
\makeatother

\begin{document}

\title[Hierarchy-Aware SPM Recognition]{Beyond Phase Recognition: Hierarchy-Aware Surgical Process Model Recognition}

\author*[1]{\fnm{Ali} \sur{Bahari Malayeri}}\email{ali.baharimalayeri@balgrist.ch}
\author[1]{\fnm{Matthias} \sur{Seibold}}
\author[2]{\fnm{Felix} \sur{\"Ottl}}
\author[3]{\fnm{Darius} \sur{Lenzlinger}}
\author[1]{\fnm{Nicola} \sur{Cavalcanti}}
\author[2]{\fnm{Armando} \sur{Hoch}}
\author[2]{\fnm{Patrick} \sur{Zingg}}
\author[1]{\fnm{Philipp} \sur{F\"urnstahl}}

\affil*[1]{\orgdiv{Research in Orthopedic Computer Science (ROCS), Balgrist University Hospital, University of Zurich, Zurich, Switzerland}}
\affil[2]{\orgdiv{Department of Orthopedics}, \orgname{Balgrist University Hospital, University of Zurich}, \city{Zurich}, \country{Switzerland}}
\affil[3]{\orgname{University of Zurich}, \orgaddress{\city{Zurich}, \country{Switzerland}}}
\abstract{%
\textbf{Purpose:} Surgical phase recognition (SPR) provides broad procedural context but cannot capture fine-grained steps and actions. Surgical process models (SPMs) provide a clinically meaningful hierarchical representation, yet recognizing multiple SPM levels from video remains sparsely investigated. We identify promising architectures and extend them to enable fully online hierarchical recognition of SPM using a novel egocentric Total Hip Arthroplasty (THA) video dataset and publicly available  datasets.

\textbf{Methods:} We recorded 50 primary THA procedures from an egocentric view and annotated each video with phase, step, and action labels from a THA-specific SPM developed with expert surgeons. An initial comparison of fully online architectures, visual encoders, and temporal aggregators identified DINOv3-L with a causal GRU as the reference model. We extended this model with different hierarchy-aware strategies to predict the full three-level SPM on our THA dataset and the public DRF-MIPO dataset.

\textbf{Results:} The best hierarchy-aware configurations reach 92.40\% phase and 71.10\% element accuracy on THA and 98.38\% and 93.45\% on DRF-MIPO, improving over independently trained single-level models across both hierarchy levels and datasets. Even without hierarchy-aware modeling, our reference model outperforms all eight reimplemented state-of-the-art SPR architectures.

\textbf{Conclusion:} A strong pretrained encoder with a causal temporal model achieves state-of-the-art SPR benchmark performance and provides an effective foundation for fully online hierarchical SPM recognition. Modeling the SPM hierarchy improves recognition at both levels, although fine-grained element recognition remains the more challenging task. Our results establish hierarchical SPM recognition as a promising next step beyond phase recognition in surgical workflow analysis.}


\maketitle

\section{Introduction and related work}\label{sec:intro}

Surgical procedures are complex, temporally structured processes that can be hierarchically decomposed into phases, steps, and actions. Surgical workflow analysis aims to recover this representation from intraoperative data, providing intelligent systems with the procedural context for automated documentation, context-aware guidance or robotic autonomy \cite{maierhein2022surgical}. A widely studied task in surgical workflow analysis is automatic surgical phase recognition (SPR), which classifies surgical video frames into coarse, pre-defined procedural phases \cite{demir2023workflow}. This focus on the coarsest level of surgical workflow representation has yielded strong results within individual datasets and procedures: published phase accuracies reach 95\% for laparoscopic cholecystectomy on Cholec80 \cite{yin2025dacat}, with similarly strong results for other procedures \cite{ramesh2021multitask}. Although obtained under dataset-specific protocols \cite{funke2023metrics,rivoir2024pitfalls}, these results collectively demonstrate the substantial progress in state-of-the-art learning-based SPR across diverse procedures.

While phases provide useful information about surgical progress, the underlying finer-grained steps and actions capture procedural details of greater clinical relevance, highlighting the need for more granular  representations \cite{ramesh2021multitask}. Several fine-grained representations have been proposed, such as action triplets \cite{nwoye2022rendezvous} and semantic scene graphs \cite{ozsoy2022fourdor}. However, these representations remain inherently stateless with respect to the course of the operation, describing only what is happening in the current surgical scene. Unlike scene descriptors, surgical process models (SPMs) represent the complete operative timeline, structuring an operation into nested procedural units at multiple levels of abstraction. Traditionally,  these models have been constructed through expert knowledge and manual observation. Among the various proposed representations, those originating from the work of Jannin and Neumuth \cite{lalys2014surgical,neumuth2011modeling} are particularly well established. We refer to the frame-wise classification of surgical videos across multiple nested levels of the SPM hierarchy as hierarchical SPM recognition.

While SPMs are well established as a conceptual framework, recognition across their nested levels from surgical videos remains largely unexplored. Multi-level surgical workflow recognition has been investigated in laparoscopic gastric bypass (phases and steps) \cite{ramesh2021multitask}, robotic prostatectomy \cite{ayobi2025grasp}, ophthalmic surgery \cite{hu2024ophnet}, and open orthopedic surgery \cite{drfmipo2025}. However, most of these studies do not incorporate the known hierarchical relationship between levels; model training and evaluation are performed independently at each level \cite{ramesh2021multitask,ayobi2025grasp,hu2024ophnet,drfmipo2025}. Where hierarchical relationships are explicitly modeled \cite{hao2025hct,ramesh2023weakly}, they primarily serve as internal architectural components or auxiliary training signals for surgical phase recognition, and the gain over independently trained single-level models is not directly evaluated. This research gap is particularly evident in egocentric video analysis of open surgery, where recognition has largely been limited to flat phase classification \cite{fujii2024egosurgery}. In Total Hip Arthroplasty (THA) specifically, the only prior study classified phases and instruments in individual frames rather than continuous video \cite{kang2024egocentric}. To the best of our knowledge, no prior work performed multilevel temporal SPM prediction on real surgery recordings from an egocentric viewpoint.

Addressing these gaps requires architectures tailored to hierarchical recognition in surgery. Recent advances in general computer vision, including architectural design, self-supervised representation learning, and large-scale pretraining, have yielded powerful visual foundation models \cite{woo2023convnextv2,simeoni2025dinov3} with promising potential for specialized domains such as surgery. Building on these advances, we first conduct a systematic architecture comparison to identify a strong representative model architecture for fully online hierarchical SPM recognition. In this context, we benchmark pretrained visual encoders paired with standard causal temporal prediction heads against representative state-of-the-art SPR architectures \cite{jin2018svrcnet,czempiel2020tecno,gao2021transsvnet,yin2025dacat}. Given the sensitivity of published results to data partitions, metric implementation, and causal inference constraints \cite{funke2023metrics,rivoir2024pitfalls}, we reimplement and evaluate all architectures under a common fully online protocol using Cholec80 as an established reference benchmark.

Building on the preceding architecture evaluation, we investigate different hierarchy-aware modeling strategies to support recognition across multiple levels of the SPM hierarchy. We consider the workflow phase and the element levels, with the latter representing the finest annotated procedural unit at each frame, either a step or an action. The hierarchy-aware strategies are evaluated on our novel THA dataset and the publicly available DRF-MIPO dataset \cite{drfmipo2025}. The contributions of this paper are stated as follows:
\begin{enumerate}
\item We systematically evaluate established visual and temporal modeling approaches under consistent fully online conditions, providing insights into their performance for surgical workflow recognition and informing the development of hierarchical SPM recognition models.
\item We introduce fully online hierarchical SPM recognition, explicitly incorporating the workflow hierarchy into training and systematically evaluate different modeling strategies.
\item We establish \dsname{}, a new egocentric dataset comprising 50 primary THA procedures performed through the direct anterior approach and annotated with the phase, step, and action labels according to the SPM. All code and a de-identified subset of 10 procedures will be made publicly available upon acceptance.
\end{enumerate}

\section{Methods}\label{sec:methods}

\subsection{Problem definition and SPM hierarchy encoding}\label{subsec:problem}

Building on the phase--step--action hierarchy of the SPM framework of Jannin~\cite{lalys2014surgical} and established fully online evaluation protocols for surgical phase recognition \cite{funke2023metrics,rivoir2024pitfalls}, we formulate surgical workflow recognition as frame-wise prediction. Videos are sampled at 1\,fps, and predictions at time $t$ are based exclusively on the current and preceding frames $x_{1:t}$, i.e., recognition is fully online: prediction is causal, with no access to future frames.

For the recognition problem, we consider two tasks: \emph{surgical phase recognition} $\mathrm{P}$ with class set $\mathcal{Y}^{\mathrm{P}}$ and \emph{workflow element recognition} $\mathrm{E}$ with class set $\mathcal{Y}^{\mathrm{E}}$. The latter combines steps and actions into a single set of unique classes. This simplifies the frame-wise prediction task, as actions are short-duration activities that do not cover the entire procedure. Since intermediate step labels can be derived deterministically from workflow-element predictions through the SPM hierarchy (Fig.~\ref{fig:spm}), the two recognition tasks retain the complete three-level representation.

Our objective is to learn a model $f_\theta$ that, at each timestep $t$, predicts the posterior probabilities $p^{\mathrm{P}}_t$ over the phase classes $\mathcal{Y}^{\mathrm{P}}$ and $p^{\mathrm{E}}_t$ over the workflow-element classes $\mathcal{Y}^{\mathrm{E}}$. The SPM hierarchy defines a unique parent phase for each workflow element, which we encode as a binary incidence matrix $M \in \{0,1\}^{|\mathcal{Y}^{\mathrm{P}}| \times |\mathcal{Y}^{\mathrm{E}}|}$, where $M_{kj}=1$ if and only if workflow element $j$ belongs to phase $k$. The prediction task and the notion of hierarchically consistent prediction are\begin{equation}
\big(p^{\mathrm{P}}_t, p^{\mathrm{E}}_t\big) = f_\theta\big(x_{1:t}\big),
\qquad
M_{\hat y^{\mathrm{P}}_t,\, \hat y^{\mathrm{E}}_t} = 1,
\label{eq:task}
\end{equation}
where $\hat y^{\ell}_t = \arg\max_k p^{\ell}_t(k)$ for $\ell \in \{\mathrm{P}, \mathrm{E}\}$. A prediction pair is hierarchy-consistent if the predicted phase is the parent of the predicted element.

\subsection{Datasets}\label{subsec:dataset}


\textbf{\dsname{}} comprises 50 primary cementless THA procedures with a direct anterior approach conducted by four senior orthopedic surgeons at Balgrist University Hospital, Zurich, Switzerland. Only routine procedures without intraoperative complications were included, and patients with prior hip surgery were excluded. This clinical study (NCT05993845) was approved by the Cantonal Ethics Committee of Zurich, and informed consent was obtained from all patients and operating-room staff. Each procedure was recorded using a GoPro Hero 12 camera ($1920 \times 1080$, 30\,fps) mounted on the operating surgeon's head. Recordings cover the entire surgery, from first palpation of the bony landmarks to completed wound closure. In total, the dataset contains 57.3 hours of labeled egocentric video at 1\,fps, with individual sessions lasting $68.7 \pm 12.9$ min (range 40.7 to 110.9).

\begin{figure}[t]
\centering
\includegraphics[width=0.9\linewidth]{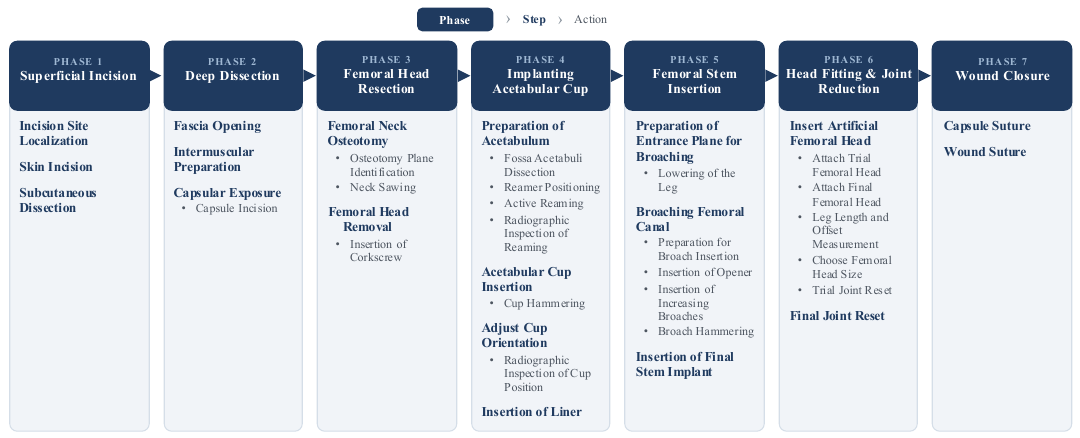}
\caption{The three-level surgical process model of \dsname{}. The 7 phases are shown in temporal order, each with its steps and actions listed beneath, color-coded by hierarchy level.}
\label{fig:spm}
\end{figure}

The hierarchical annotation scheme for the dataset is defined by a THA-specific SPM \cite{lalys2014surgical}, developed by a group of orthopedic surgeons and validated by board-certified senior hip surgeons following the methodology from our previous work \cite{carrillo2022spm}. The SPM is organized as a hierarchical tree with three levels: 7 phases represent the major stages of the operation, 19 steps represent goal-directed work units within phases, and actions representing distinct acts within steps, as illustrated in Fig.~\ref{fig:spm}. During annotation, each video frame was assigned to the deepest applicable node in the hierarchy: an action when applicable, or otherwise the corresponding step. The associated step and phase labels were then obtained by traversing the hierarchy upward, ensuring hierarchical consistency by construction. Annotation was performed at 1\,fps by a medical student under supervision and review of expert surgeons. The resulting workflow-element level comprises 33 classes combining 20 actions and 13 steps. The remaining 6 steps are not included as separate classes because their annotated intervals are represented by their corresponding actions. Compared with the phase level, the element level exhibits far finer granularity and greater class imbalance (median segment 24\,s versus 277\,s, Supplementary Table~S1). For training our models, the procedures were randomly split into 35 for training and 15 for testing.
\quad\newline
\noindent\textbf{DRF-MIPO} \cite{drfmipo2025} is an open dataset of 50 distal radius fracture osteosynthesis surgeries recorded from an external view and annotated with 5 phases, 8 steps, and 19 tasks. Following the formulation in Section~\ref{subsec:problem}, we combine steps and tasks into 32 workflow-element classes, while retaining the originally published training/validation/test split (25/8/17 procedures) unchanged.
\quad\newline
\noindent\textbf{Cholec80} \cite{twinanda2017endonet} comprises 80 laparoscopic cholecystectomy videos. Although annotated only at the phase level, it serves as the most established benchmark for evaluating SPR performance. We use the standard split of prior work, the first 40 videos for training and the last 40 for testing.

\subsection{Architecture selection}\label{subsec:reference}

We first compare state-of-the-art architectures to identify strong candidates as the basis for our hierarchy-aware SPM recognition approach. The systematic benchmarking comprises three different evaluations. First, we benchmarked eight established fully online SPR architectures spanning recurrent (e.g., SV-RCNet \cite{jin2018svrcnet}), temporal-convolutional and multistage (e.g., TeCNO \cite{czempiel2020tecno}), and attention-based (e.g., Trans-SVNet \cite{gao2021transsvnet} and DACAT \cite{yin2025dacat}) approaches. Using their officially released implementations, we compare these architectures against more general-purpose models combining pretrained visual encoders with causal temporal prediction heads. Second, we included 13 general-purpose visual encoders (e.g., DINOv3 \cite{simeoni2025dinov3} and CLIP \cite{radford2021clip}) and 6 surgical or medical encoders (e.g., SurgeNet-XL \cite{jaspers2025surgenet}), while keeping the temporal aggregator and training setup fixed. Third, we compare eight temporal aggregators, e.g., GRU, TCN, and Mamba, while keeping the visual encoder and training setup fixed.

Architecture selection was performed in two stages. First, we evaluated phase-level performance on Cholec80 \cite{twinanda2017endonet}, with the full results reported in Supplementary Table S5. Second, we evaluated a representative subset of these architectures on \dsname{} (Section~\ref{subsec:dataset}) at both the phase and the element level. This subset was selected based on the Cholec80 results, omitting architectures outperformed by a stronger member of the same methodological family. The best-performing configuration of this architecture selection, combining DINOv3-L \cite{simeoni2025dinov3} as the visual encoder with a causal gated recurrent unit (GRU), was selected as the architectural basis for our hierarchy-aware SPM recognition approach described in the following section.

\subsection{Hierarchy-aware SPM recognition}\label{subsec:hierarchy}

\begin{figure}[t]
\centering
\includegraphics[width=0.9\linewidth]{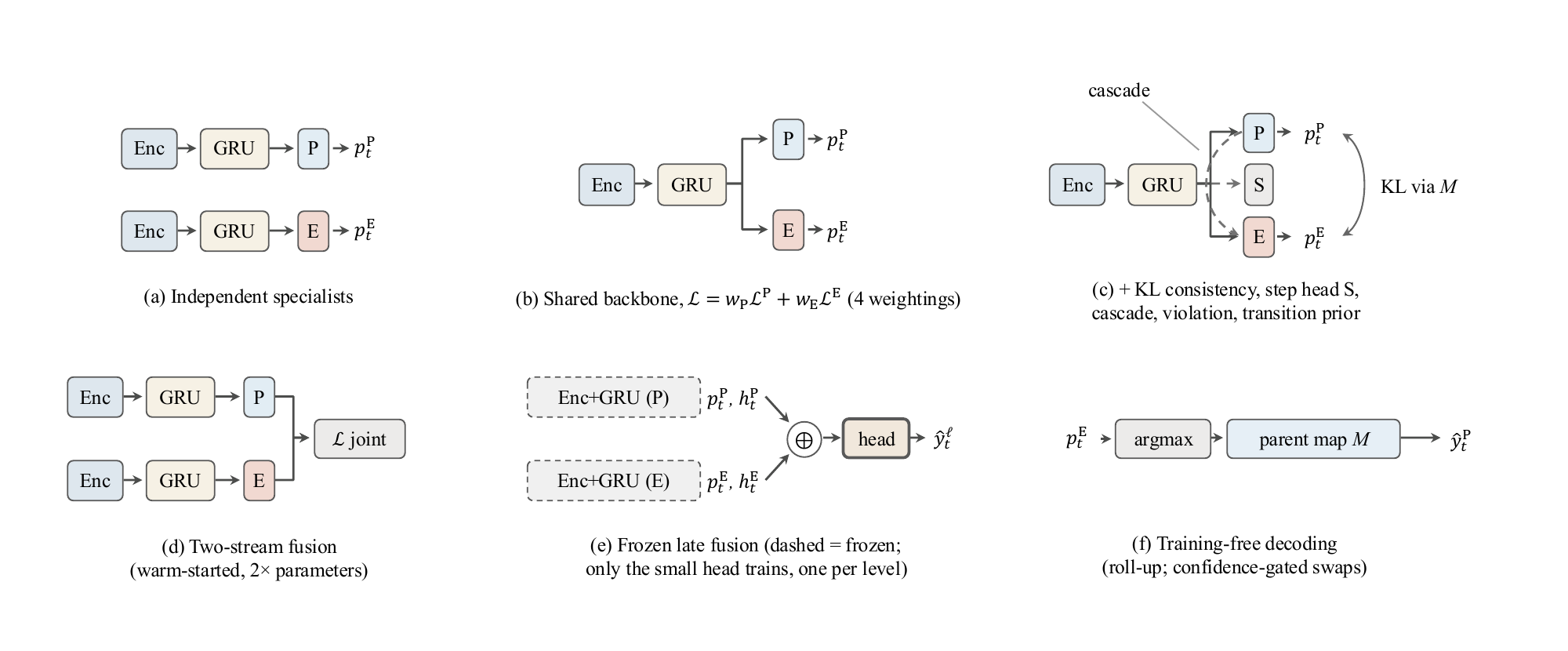}
\caption{The hierarchy-aware variants. Enc: encoder; GRU: causal GRU; P, S, E: phase, step, and element heads; dashed boxes are frozen, the green box is the only trainable part of (e).}
\label{fig:mechanisms}
\end{figure}

Building on the architecture selection benchmark, we investigate several strategies for extending the DINOv3-L + GRU reference model to hierarchy-aware SPM recognition. As a starting point, we introduce separate prediction heads for the phase and element tasks, while further strategies involve modifications of the  architecture, training objectives, and inference procedure. The reference architecture embeds frames by the class token of the ViT-L/16 encoder, with the top 6 of 24 transformer blocks fine-tuned (75.6M trainable parameters). The GRU has hidden size 512, and its hidden state persists over the whole procedure. All hierarchy-aware variants share this encoder, GRU, data, and training regime and differ only in heads, losses, or decoding (Fig.~\ref{fig:mechanisms}). \textbf{Independent single-level models} train one network per task, with no cross-level information. The \textbf{shared multitask model} uses a common encoder and GRU backbone with separate phase and element prediction heads, jointly trained on both tasks. We first evaluate this multitask model using different loss-weighting strategies, $\mathcal{L} = w_{\mathrm{P}}\, \mathcal{L}^{\mathrm{P}}_{\mathrm{wCE}} + w_{\mathrm{E}}\, \mathcal{L}^{\mathrm{E}}_{\mathrm{wCE}}$, with weights $(w_{\mathrm{P}}, w_{\mathrm{E}}) \in \{(1, 0.3), (1, 1), (0.3, 1)\}$ or uncertainty weighting.

We then investigate five mechanisms for incorporating prior knowledge from the SPM hierarchy: (i) a KL-consistency term ($\gamma = 0.1$) between $M p^{\mathrm{E}}_t$ and $p^{\mathrm{P}}_t$ in either or both directions, encouraging phase and element predictions to remain hierarchically consistent; (ii) an internal step head, introducing supervision at the intermediate level of the hierarchy; (iii) a coarse-to-fine cascade feeding the phase posterior to the element head, testing whether coarse phase context improves fine-grained workflow-element recognition; (iv) a violation penalty discouraging SPM-inconsistent phase-element predictions; and (v) a transition prior derived from the empirical phase-to-phase transition frequencies of the training set to incorporate temporal transition information. \textbf{Two-stream fusion} couples two independently trained single-level models through a joint loss, warm-started from the respective specialists ($2\times$ trainable parameters). \textbf{Frozen late fusion} instead keeps both specialists fixed and trains two small per-frame heads on their concatenated outputs (softmax probabilities, recurrent features, or both), one per recognition level, with an additional consistency term. To distinguish the effects of hierarchy-aware training from explicit consistency enforcement, all learned variants  are initially evaluated using unconstrained per-level argmax predictions, without enforcing hierarchical consistency (Eq.~\eqref{eq:task}). Finally, \textbf{training-free decoding} exploits the SPM directly at inference. Element-to-phase roll-up maps the predicted workflow elements to their parent phases, ensuring hierarchical consistency by construction. Confidence-gated corrections further allow the two independent specialists to correct each other: when they disagree, the less confident prediction is replaced by the hierarchy-consistent alternative from the more confident model. The confidence thresholds are determined empirically through a grid search on the training procedures. All approaches are evaluated on EgoTHA and DRF-MIPO \cite{drfmipo2025}.

\subsection{Evaluation}\label{sec:experiments}

All architectures are compared under one protocol using identical data partitions, frames, labels, and metric implementations. Reimplemented architectures follow their originally published configurations, while the architecture selection study varies one component at a time. All hierarchy-aware variants are trained end-to-end with AdamW (learning rate $10^{-4}$, weight decay $10^{-2}$, constant schedule) for 50 epochs, using per-frame cross-entropy with inverse-frequency class weights from the training set. Surgical videos are processed in temporal order in 256-frame chunks with truncated gradients, maintaining the recurrent state between chunks and resetting it between surgeries. Augmentation comprises rescaling, shift-scale-rotate perturbations, random $224 \times 224$ crops, and photometric jitter. Training was performed on multiple NVIDIA A100 GPUs (40\,GB). Following standard practice \cite{funke2023metrics}, accuracy, macro F1, and macro Jaccard are reported as mean $\pm$ std over the test procedures, the macro metrics averaged over the classes present in each procedure. On Cholec80, accuracy follows the official relaxed evaluation, which tolerates errors within 10\,s of phase transitions \cite{funke2023metrics}. For joint phase-element predictions, consistency is the fraction of frames whose phase-element pair satisfies Eq.~\eqref{eq:task}.

\section{Results}\label{sec:results}

We first summarize the architecture selection results (Section~\ref{subsec:phase-results}), with the full benchmark reported in the supplementary material. Section~\ref{subsec:multilevel-results} then presents the evaluation and comparison of the different hierarchy-aware recognition strategies.

\subsection{Architecture selection}\label{subsec:phase-results}

The architecture evaluation on Cholec80 shows that DINOv3-L with a causal GRU matches the strongest published results for SPR. Table~\ref{tab:tha} presents the corresponding performance results on the EgoTHA dataset. Also in this dataset, DINOv3-L with a causal GRU outperforms
all eight reimplemented specialized SPR architectures across all three metrics, exceeding the strongest baseline, DACAT \cite{yin2025dacat}, by one to three percentage points. The component comparisons reveal substantially larger performance differences between visual encoders than between temporal aggregators.  DINOv3-L is the strongest encoder, with phase accuracy ranging from 55.96\% to 91.11\% across encoders. Among temporal aggregators, GRU performed best as well, although the differences were considerably smaller (87.57\% to 91.11\%).
At the element level, recognition is consistently more challenging: the reference model (DINOv3-L + GRU) reaches an accuracy of 70.04\%, compared with 91.11\% at the phase level. Per-class results are given in Supplementary Tables~S3 and S4.

\begin{table}[h]
\centering
\caption{\dsname{} results at the phase and element levels, in \%: the selected, best-performing reference model, the strongest specialized SPR architectures (original backbones in parentheses), and representative component swaps around the reference. The best performance is marked in bold and second best is underlined. A full comparison is given in Supplementary Table~S2.}
\label{tab:tha}
\footnotesize
\setlength{\tabcolsep}{3pt}
\renewcommand{\arraystretch}{0.86}
\fitwidth{%
\begin{tabular}{lcccccc}
\toprule
 & \multicolumn{3}{c}{Phase (7 classes)} & \multicolumn{3}{c}{Workflow element (33 classes)} \\
\cmidrule(lr){2-4}\cmidrule(lr){5-7}
Method & Accuracy & Macro F1 & Macro Jacc. & Accuracy & Macro F1 & Macro Jacc. \\
\midrule
\multicolumn{7}{l}{\emph{Reimplemented fully online architectures}} \\
ConvNeXt-LSTM (ConvNeXt-T + LSTM) \cite{rivoir2024pitfalls} & 88.54$\pm$9.19 & 88.18$\pm$3.70 & 80.53$\pm$5.16 & 60.49$\pm$8.35 & 42.28$\pm$7.69 & 32.91$\pm$7.10 \\
DACAT (ConvNeXt-V2-T dual stream) \cite{yin2025dacat} & 89.94$\pm$8.48 & 89.58$\pm$4.59 & 82.92$\pm$6.31 & 60.81$\pm$9.70 & 43.77$\pm$9.33 & 34.56$\pm$8.40 \\
Reference (DINOv3-L + GRU) & \textbf{91.11$\pm$9.41} & \textbf{91.42$\pm$4.23} & \textbf{85.55$\pm$6.46} & \textbf{70.04$\pm$11.10} & \textbf{56.93$\pm$10.14} & \textbf{46.87$\pm$10.33} \\
\midrule
\multicolumn{7}{l}{\emph{Visual encoder swap (causal GRU fixed)}} \\
ConvNeXt-V2-L & 90.51$\pm$8.35 & 90.08$\pm$6.69 & 83.75$\pm$8.54 & \underline{67.52$\pm$10.51} & 50.76$\pm$8.39 & 41.07$\pm$8.32 \\
CLIP ViT-L/14 & 83.65$\pm$7.39 & 81.82$\pm$3.68 & 71.71$\pm$4.53 & 52.49$\pm$11.34 & 39.43$\pm$7.28 & 29.50$\pm$6.39 \\
SurgeNet-XL & 55.96$\pm$17.87 & 38.06$\pm$9.44 & 30.82$\pm$9.29 & 17.16$\pm$7.77 & 1.84$\pm$0.64 & 1.13$\pm$0.46 \\
\midrule
\multicolumn{7}{l}{\emph{Temporal aggregator swap (DINOv3-L encoder fixed)}} \\
LSTM & \underline{90.79$\pm$8.51} & \underline{90.98$\pm$3.89} & \underline{84.77$\pm$5.62} & 67.13$\pm$10.31 & \underline{55.46$\pm$9.76} & \underline{44.81$\pm$10.12} \\
TCN & 89.58$\pm$9.24 & 89.27$\pm$5.57 & 82.58$\pm$6.67 & 66.34$\pm$9.66 & 54.03$\pm$8.13 & 42.55$\pm$8.34 \\
Mamba & 87.57$\pm$8.78 & 87.03$\pm$5.72 & 78.85$\pm$7.41 & 65.35$\pm$10.78 & 51.97$\pm$10.27 & 41.38$\pm$9.91 \\
\bottomrule
\end{tabular}}
\end{table}

\subsection{Hierarchy-aware SPM recognition}\label{subsec:multilevel-results}

Table~\ref{tab:hierarchy} summarizes the results of our hierarchy-aware approach including the most relevant variants. Compared with the independent single-level models (a), joint learning improves phase recognition accuracy but reduces workflow element recognition accuracy: sharing the backbone (b) improves phase recognition in 10 of the 11 shared configurations, while element recognition accuracy decreases by 1.3 to 4.0 percentage points. The coarse-to-fine cascade (c) yields among the lowest workflow element recognition accuracies, suggesting that incorporating phase-level predictions does not necessarily improve fine-grained recognition. Similarly, consistency regularization (c) provides limited additional benefit, as predictions from the shared architecture are already hierarchically consistent in approximately 98\% of frames. Two-stream fusion (d, $2\times$ parameters) achieves performance close to the independent specialists (a), with differences between $-0.62$ and $+0.53$ percentage points. In contrast, frozen late fusion (e), which trains small prediction heads on the outputs of the fixed specialists, improves both levels, by 1.00 (phase) and 1.06 (element) percentage points in its best configuration.

The predefined SPM hierarchy also enables phase predictions to be derived directly from workflow elements, without additional phase-level supervision. Mapping the predicted elements up to their parent phases achieves 91.06\% phase recognition accuracy, closely matching the 91.11\% of the dedicated phase model. Confidence-gated corrections between the independent specialists (f, Table~\ref{tab:hierarchy}, last row) further improve phase recognition by 0.44 percentage points, whereas element-level accuracy remains slightly below the independent baseline ($-0.08$).

On DRF-MIPO (Section~\ref{subsec:dataset}), the hierarchy-aware variants improve both recognition levels: joint training increases phase accuracy by up to 2.8 and element accuracy by up to 2.3 percentage points. As on EgoTHA, element-to-phase roll-up achieves phase accuracy comparable to the dedicated phase model  (95.93\% versus 95.55\%). A more detailed analysis of all variants and combinations is given in Supplementary Table~S6.

\begin{table}[h]
\centering
\caption{Representative hierarchy-aware variants, one per family. Letters denote the variant families of Fig.~\ref{fig:mechanisms}. Accuracy $\pm$ std, in \%. $\Delta$: difference to the independent baseline (first row). Consistency: fraction of taxonomy-valid phase-element pairs. Bold: best per level. $\ddagger$: confidence-gated corrections between the specialists (Section~\ref{subsec:hierarchy}), one column per correction direction. DRF-MIPO columns: the same study on its two derived levels.}
\label{tab:hierarchy}
\footnotesize
\setlength{\tabcolsep}{4pt}
\renewcommand{\arraystretch}{0.86}
\fitwidth{%
\begin{tabular}{lcccccccccc}
\toprule
 & \multicolumn{5}{c}{\dsname{}} & \multicolumn{5}{c}{DRF-MIPO} \\
\cmidrule(lr){2-6}\cmidrule(lr){7-11}
Configuration & Phase & $\Delta$ & Element & $\Delta$ & Consistency & Phase & $\Delta$ & Element & $\Delta$ & Consistency \\
\midrule
Independent single-level models (a) & 91.11$\pm$9.41 & --- & 70.04$\pm$11.10 & --- & 94.75 & 95.55$\pm$4.95 & --- & 91.16$\pm$4.67 & --- & 95.35 \\
\midrule
Shared multitask, equal weighting (b) & 92.24$\pm$9.19 & +1.13 & 68.76$\pm$11.43 & -1.28 & 98.33 & 96.81$\pm$4.91 & +1.26 & 92.72$\pm$5.11 & +1.56 & 99.54 \\
+ consistency, phase to element (c) & \textbf{92.40}$\pm$9.25 & +1.29 & 68.18$\pm$11.66 & -1.86 & 98.10 & 97.59$\pm$4.83 & +2.04 & \textbf{93.45}$\pm$5.10 & +2.29 & 99.66 \\
+ internal step head (c) & 92.15$\pm$9.31 & +1.04 & 68.40$\pm$11.27 & -1.64 & 98.51 & 97.31$\pm$4.70 & +1.76 & 91.57$\pm$5.08 & +0.41 & 99.32 \\
+ coarse-to-fine cascade (c) & 91.47$\pm$9.42 & +0.36 & 67.01$\pm$11.06 & -3.03 & 98.18 & \textbf{98.38}$\pm$2.62 & +2.83 & 93.17$\pm$4.87 & +2.01 & 98.56 \\
\midrule
Two-stream fusion, equal weighting (d) & 91.64$\pm$9.10 & +0.53 & 69.42$\pm$10.40 & -0.62 & 93.99 & 97.35$\pm$3.38 & +1.80 & 92.53$\pm$4.49 & +1.37 & 95.76 \\
\midrule
Frozen late fusion, softmaxes (MLP) (e) & 92.11 & +1.00 & \textbf{71.10} & +1.06 & 99.29 & 96.02 & +0.47 & 91.71 & +0.55 & 97.32 \\
Frozen late fusion, features (MLP) (e) & 91.94 & +0.83 & 69.41 & -0.63 & 98.17 & 96.86 & +1.31 & 91.85 & +0.69 & 98.48 \\
\midrule
Gated cross-corrections between the specialists$^\ddagger$ (f) & 91.55 & +0.44 & 69.96 & -0.08 & --- & 96.39 & +0.84 & 91.83 & +0.67 & --- \\
\bottomrule
\end{tabular}}
\end{table}

\section{Discussion}\label{sec:discussion}
The goal of this study was to advance surgical workflow recognition beyond coarse phase classification toward hierarchical surgical process models. To this end, we introduced \dsname{}, a novel egocentric in-vivo THA dataset, and investigated different hierarchy-aware recognition strategies. To establish a strong architectural foundation, we systematically compared specialized SPR architectures with general-purpose pretrained visual encoders and causal temporal prediction heads. The results highlight two main findings.

First, the choice of the visual encoder has substantially greater impact on performance than the temporal architecture. On EgoTHA, exchanging the encoder moves accuracy by up to 53 percentage points, whereas exchanging the temporal aggregator results in differences of only a few percent. Interestingly, DINOv3-L, a general-purpose encoder with a single-layer causal GRU, outperforms all eight reimplemented state-of-the-art SPR architectures at both recognition levels. The same trend is observed on Cholec80, where none of the surgical or medical encoders can match the accuracy of the strongest general-purpose encoder. Moreover, pretraining on a mismatched surgical domain can even be detrimental, as illustrated by the collapse of SurgeNet-XL on \dsname{}. These findings suggest that a strong pretrained encoder with a standard causal head provides a strong baseline for a new surgical domain.

Second, the SPM hierarchy provides a useful learning signal with dataset-dependent strengths. On \dsname{}, joint training improves phase recognition in 10 of the 11 shared configurations, while frozen late fusion improves both levels by about one percentage point. On DRF-MIPO, hierarchy-aware training improves recognition at both levels, with gains of up to 2.8 percentage points at the phase and 2.3 at the element level. Consistency regularization provides limited additional benefit, as shared models already produce hierarchy-consistent pairs on about 98\% of frames. Across both datasets, mapping  workflow elements to their parent phases matches the accuracy of dedicated phase models without ever training on phase labels. Thus, a single element-level model can provide both fine-grained surgical  context and the overall phase timeline, while improving fine-grained recognition remains the central challenge.

This study has several limitations. The newly introduced \dsname{} dataset comprises procedures from only a single center, performed using one standardized surgical approach by four surgeons. Furthermore, all results were obtained on a single 35/15 training--test split with one training run per configuration, where run-to-run variance is about one percentage point. Future work will investigate pretraining vision encoders specifically suited to open surgery, multi-view recognition using the full operating-room camera setup, and validation across centers and procedures.

\section{Conclusion}\label{sec:conclusion}
We introduced fully online hierarchical SPM recognition together with \dsname{}, an egocentric THA dataset with strictly nested SPM labels. By utilizing a modern pretrained encoder with a standard causal temporal head, our approach outperforms all evaluated specialized architectures at both recognition levels and achieves performance comparable to the state-of-the-art in SPR on the established Cholec80 benchmark. Hierarchy-aware strategies further improve recognition performance on both evaluated datasets, although their benefits vary across configurations. Our findings support extending surgical workflow recognition beyond phases toward more detailed procedural understanding, while improving fine-grained element recognition accuracy remains an important open challenge.


\bmhead{Data and Code availability} Due to the laborious manual de-identification of in-vivo recordings, 10 anonymized \dsname{} procedures will be released at publication, and the code upon acceptance.


\bmhead{Ethics approval} Approved by the Cantonal Ethics Committee of Zurich (BASEC No.\ 2023-00748), with informed consent from all patients and operating-room staff.

\bibliography{sn-bibliography}

\clearpage
\setcounter{section}{0}
\section*{Supplementary Material}\label{sec:supplementary}

\renewcommand{\thesection}{S\arabic{section}}
\renewcommand{\thetable}{S\arabic{table}}
\makeatletter\renewcommand{\theHtable}{S\arabic{table}}\renewcommand{\theHsection}{S\arabic{section}}\makeatother
\setcounter{table}{0}

\section{Dataset statistics}

Table~\ref{tab:dataset} reports the per-level statistics of \dsname{} over all 50 procedures at 1\,fps.

\begin{table}[tp]
\centering
\caption{Annotation levels of \dsname{}. Seg./proc.: mean segments (maximal runs of one class) per procedure; class share: smallest and largest per-class frame fraction.}
\label{tab:dataset}
\footnotesize
\begin{tabular}{lcccc}
\toprule
Level & Classes & Seg./proc. & Median seg. (s) & Class share, min--max (\%) \\
\midrule
Phase & 7 & 11.6 & 277 & 5.0--21.6 \\
Step & 19 & 24.0 & 111 & 0.5--13.1 \\
Finest unit (step or action) & 33 & 63.9 & 24 & 0.2--9.0 \\
\bottomrule
\end{tabular}
\end{table}

\section{Evaluated models}

The architecture comparison covered the following models. Implementation and training follow the common protocol of the main paper.

\paragraph{Specialized SPR architectures} SV-RCNet \cite{jin2018svrcnet} (recurrent), TMRNet \cite{jin2021tmrnet} (recurrent with long-range memory), TeCNO \cite{czempiel2020tecno} (multistage temporal convolution), NETE \cite{yi2022nete} (multistage with GRU), Trans-SVNet \cite{gao2021transsvnet} (attention), SAHC \cite{ding2022sahc} (hierarchical TCN with attention), ConvNeXt-LSTM \cite{rivoir2024pitfalls}, and DACAT \cite{yin2025dacat} (dual-stream adaptive clip).

\paragraph{General-purpose visual encoders} Supervised ViT-L \cite{dosovitskiy2021vit} and ResNet-50 \cite{he2016resnet}, masked autoencoders MAE ViT-L \cite{he2022mae} and Hiera-L \cite{ryali2023hiera}, masked-convolutional ConvNeXt-V2-L \cite{woo2023convnextv2}, self-distilled DINOv2-L \cite{oquab2024dinov2} and DINOv3-L \cite{simeoni2025dinov3}, language-image CLIP \cite{radford2021clip} and SigLIP2 \cite{tschannen2025siglip2}, autoregressive AIMv2-L \cite{fini2025aimv2}, the JEPA variants I-JEPA \cite{assran2023ijepa} and V-JEPA~2 \cite{assran2025vjepa2}, and segmentation-pretrained SAM \cite{kirillov2023sam}.

\paragraph{Surgical and medical encoders} SurgeNet-XL \cite{jaspers2025surgenet}, LemonFM \cite{che2026lemon}, EndoViT \cite{batic2024endovit}, BiomedCLIP \cite{zhang2023biomedclip}, Endo-FM \cite{wang2023endofm}, and PeskaVLP \cite{yuan2024peskavlp}.

\paragraph{Temporal aggregators} GRU, LSTM, xLSTM, RWKV-6, Mamba, S4D, dilated TCN, and a causal Transformer.

\section{Full THA comparison}

Table~\ref{tab:tha-full} reports the complete architecture comparison on \dsname{}. Table~1 of the main paper shows the subset discussed in the text.

The reference rows report the run whose checkpoint underlies all hierarchy experiments. A second run of the reference reached 71.23\% element accuracy, so single-run differences of about one percentage point lie within run-to-run variance. Across the swaps, the element-level ranking largely preserves the phase-level one, while the separations widen: the encoder range grows from 35.2 percentage points at the phase level to 52.9 at the element level, and the aggregator range from 3.5 to 5.4. The finer task amplifies component differences, and the encoder remains the dominant design decision.

\begin{table}[tp]
\centering
\caption{Full results on EgoTHA at the phase and element levels: architecture benchmark (original backbones in parentheses) and single-swap component study around the reference. Encoder pretraining as in Table~\ref{tab:cholec80}. $^\dagger$: adds an input layer normalization.}
\label{tab:tha-full}
\footnotesize
\setlength{\tabcolsep}{3pt}
\renewcommand{\arraystretch}{0.86}
\fitwidth{%
\scalebox{0.93}{%
\begin{tabular}{lcccccc}
\toprule
 & \multicolumn{3}{c}{Phase (7 classes)} & \multicolumn{3}{c}{Workflow element (33 classes)} \\
\cmidrule(lr){2-4}\cmidrule(lr){5-7}
Method & Accuracy & Macro F1 & Macro Jacc. & Accuracy & Macro F1 & Macro Jacc. \\
\midrule
\multicolumn{7}{l}{\emph{Reimplemented fully online architectures}} \\
SV-RCNet (ResNet50 + LSTM) \cite{jin2018svrcnet} & 81.70$\pm$9.71 & 77.76$\pm$7.59 & 66.72$\pm$9.15 & 48.51$\pm$10.30 & 34.59$\pm$8.98 & 24.58$\pm$7.70 \\
TeCNO (ResNet50 + MS-TCN) \cite{czempiel2020tecno} & 85.07$\pm$11.77 & 83.34$\pm$9.60 & 74.45$\pm$11.56 & 26.77$\pm$8.59 & 13.70$\pm$3.21 & 9.70$\pm$2.55 \\
TMRNet (ResNeSt50 + LSTM memory) \cite{jin2021tmrnet} & 70.77$\pm$13.99 & 63.19$\pm$11.59 & 50.88$\pm$12.05 & 25.01$\pm$5.34 & 14.45$\pm$3.29 & 9.02$\pm$2.18 \\
Trans-SVNet (ResNet50 + MS-TCN + Trans.) \cite{gao2021transsvnet} & 85.29$\pm$9.17 & 84.03$\pm$5.52 & 75.28$\pm$7.26 & 54.24$\pm$10.54 & 38.78$\pm$8.78 & 28.74$\pm$7.97 \\
NETE (InceptionV3 + MS-TCN + GRU) \cite{yi2022nete} & 82.80$\pm$10.39 & 80.15$\pm$7.74 & 70.43$\pm$8.87 & 56.33$\pm$9.48 & 36.00$\pm$5.54 & 26.76$\pm$5.07 \\
SAHC (ResNet50 + hier.\ TCN + Trans.) \cite{ding2022sahc} & 86.78$\pm$8.96 & 85.98$\pm$6.44 & 77.59$\pm$8.14 & 56.05$\pm$10.06 & 34.34$\pm$5.28 & 26.89$\pm$4.91 \\
ConvNeXt-LSTM (ConvNeXt-T + LSTM) \cite{rivoir2024pitfalls} & 88.54$\pm$9.19 & 88.18$\pm$3.70 & 80.53$\pm$5.16 & 60.49$\pm$8.35 & 42.28$\pm$7.69 & 32.91$\pm$7.10 \\
DACAT (ConvNeXt-V2-T dual stream) \cite{yin2025dacat} & 89.94$\pm$8.48 & 89.58$\pm$4.59 & 82.92$\pm$6.31 & 60.81$\pm$9.70 & 43.77$\pm$9.33 & 34.56$\pm$8.40 \\
Reference (DINOv3-L + GRU) & 91.11$\pm$9.41 & 91.42$\pm$4.23 & 85.55$\pm$6.46 & 70.04$\pm$11.10 & 56.93$\pm$10.14 & 46.87$\pm$10.33 \\
\midrule
\multicolumn{7}{l}{\emph{Visual encoder swap, general purpose (causal GRU fixed)}} \\
DINOv3-L/16 & 91.11$\pm$9.41 & 91.42$\pm$4.23 & 85.55$\pm$6.46 & 70.04$\pm$11.10 & 56.93$\pm$10.14 & 46.87$\pm$10.33 \\
ConvNeXt-V2-L & 90.51$\pm$8.35 & 90.08$\pm$6.69 & 83.75$\pm$8.54 & 67.52$\pm$10.51 & 50.76$\pm$8.39 & 41.07$\pm$8.32 \\
ViT-L/16 & 87.96$\pm$6.82 & 86.70$\pm$5.86 & 78.38$\pm$8.19 & 61.74$\pm$10.84 & 47.16$\pm$9.11 & 37.40$\pm$8.72 \\
MAE ViT-L/16 & 87.80$\pm$7.36 & 86.97$\pm$4.09 & 78.98$\pm$5.34 & 59.47$\pm$9.02 & 42.73$\pm$7.95 & 33.25$\pm$7.43 \\
DINOv2-L/14 & 85.53$\pm$7.39 & 83.98$\pm$4.00 & 74.63$\pm$5.05 & 54.86$\pm$8.70 & 41.34$\pm$7.04 & 31.52$\pm$6.10 \\
AIMv2-L/14 & 85.23$\pm$8.88 & 82.88$\pm$6.92 & 73.72$\pm$8.55 & 50.46$\pm$8.83 & 36.02$\pm$8.48 & 26.99$\pm$7.02 \\
CLIP ViT-L/14 & 83.65$\pm$7.39 & 81.82$\pm$3.68 & 71.71$\pm$4.53 & 52.49$\pm$11.34 & 39.43$\pm$7.28 & 29.50$\pm$6.39 \\
SigLIP2-L/16$^\dagger$ & 82.48$\pm$8.27 & 78.20$\pm$8.45 & 68.07$\pm$9.42 & 46.22$\pm$10.02 & 32.39$\pm$7.20 & 23.89$\pm$5.70 \\
\multicolumn{7}{l}{\emph{Visual encoder swap, surgical and medical (causal GRU fixed)}} \\
SurgeNet-XL & 55.96$\pm$17.87 & 38.06$\pm$9.44 & 30.82$\pm$9.29 & 17.16$\pm$7.77 & 1.84$\pm$0.64 & 1.13$\pm$0.46 \\
\midrule
\multicolumn{7}{l}{\emph{Temporal aggregator swap (DINOv3-L encoder fixed)}} \\
GRU & 91.11$\pm$9.41 & 91.42$\pm$4.23 & 85.55$\pm$6.46 & 70.04$\pm$11.10 & 56.93$\pm$10.14 & 46.87$\pm$10.33 \\
LSTM & 90.79$\pm$8.51 & 90.98$\pm$3.89 & 84.77$\pm$5.62 & 67.13$\pm$10.31 & 55.46$\pm$9.76 & 44.81$\pm$10.12 \\
TCN & 89.58$\pm$9.24 & 89.27$\pm$5.57 & 82.58$\pm$6.67 & 66.34$\pm$9.66 & 54.03$\pm$8.13 & 42.55$\pm$8.34 \\
Transformer & 88.82$\pm$8.49 & 89.53$\pm$3.80 & 82.64$\pm$5.64 & 64.64$\pm$8.46 & 50.07$\pm$7.22 & 39.33$\pm$6.80 \\
Mamba & 87.57$\pm$8.78 & 87.03$\pm$5.72 & 78.85$\pm$7.41 & 65.35$\pm$10.78 & 51.97$\pm$10.27 & 41.38$\pm$9.91 \\
\bottomrule
\end{tabular}}}
\end{table}

\section{Per-class results of the reference}\label{secA1}

Tables~\ref{tab:perclass-phase} and~\ref{tab:perclass-activity} report per-class precision, recall, F1, and Jaccard of the reference, in \%, pooled over all frames of the 15 held-out procedures. Recall equals the per-class accuracy. Table~\ref{tab:perclass-activity} lists every workflow element at its position in the SPM tree: the Phase and Step columns locate each element, and a dash in the Action column means that the step itself is the annotated element. Within each phase, the per-class frame counts sum exactly to the phase frame count, reflecting the strict nesting of the taxonomy.

\begin{table}[t]
\centering
\caption{Per-class results at the phase level, in \%, pooled over the 15 test procedures. Recall equals per-class accuracy.}
\label{tab:perclass-phase}
\begin{tabular}{lccccc}
\toprule
Phase & Precision & Recall & F1 & Jaccard & Frames \\
\midrule
Superficial Incision & 96.82 & 97.09 & 96.95 & 94.09 & 5834 \\
Deep Dissection & 96.16 & 94.90 & 95.52 & 91.43 & 7409 \\
Femoral Head Resection & 86.47 & 84.52 & 85.48 & 74.65 & 2313 \\
Implanting Acetabular Cup & 95.83 & 96.53 & 96.17 & 92.63 & 12058 \\
Femoral Stem Insertion & 82.17 & 95.63 & 88.39 & 79.20 & 12491 \\
Head Fitting \& Joint Reduction & 93.56 & 55.62 & 69.76 & 53.57 & 9423 \\
Wound Closure & 86.11 & 99.37 & 92.26 & 85.63 & 11818 \\
\bottomrule
\end{tabular}
\end{table}

\begin{table}[tp]
\centering
\caption{Per-class results at the workflow element level (33 classes), in \%, pooled over the 15 test procedures and arranged along the SPM tree: each row is one element, the Phase and Step columns give its position in the tree, and the Action column names the action, or shows a dash where the step itself is the annotated element. Recall equals per-class accuracy. Frames is the number of ground-truth frames.}
\label{tab:perclass-activity}
\footnotesize
\setlength{\tabcolsep}{3pt}
\renewcommand{\arraystretch}{0.95}
\fitwidth{%
\begin{tabular}{p{2.0cm} p{2.9cm} p{3.3cm} ccccc}
\toprule
Phase & Step & Action & Precision & Recall & F1 & Jaccard & Frames \\
\midrule
Superficial Incision & Incision Site Localization & --- & 96.83 & 97.14 & 96.98 & 94.15 & 4437 \\
 & Skin Incision & --- & 30.00 & 27.80 & 28.86 & 16.86 & 259 \\
 & Subcutaneous Dissection & --- & 68.40 & 78.38 & 73.05 & 57.55 & 1138 \\
\midrule
Deep Dissection & Fascia Opening & --- & 80.19 & 71.16 & 75.41 & 60.52 & 1075 \\
 & Intermuscular Preparation & --- & 74.29 & 91.17 & 81.87 & 69.30 & 3660 \\
 & Capsular Exposure & Capsule Incision & 81.59 & 66.79 & 73.45 & 58.04 & 2674 \\
\midrule
Femoral Head Resection & Femoral Neck Osteotomy & Osteotomy Plane Identification & 14.65 & 30.29 & 19.75 & 10.96 & 208 \\
 & & Neck Sawing & 51.80 & 50.66 & 51.22 & 34.43 & 454 \\
 & Femoral Head Removal & Insertion of Corkscrew & 92.81 & 55.54 & 69.50 & 53.25 & 1651 \\
\midrule
Implanting Acetabular Cup & Preparation of Acetabulum & Fossa Acetabuli Dissection & 77.64 & 82.97 & 80.22 & 66.97 & 1327 \\
 & & Reamer Positioning & 49.05 & 10.24 & 16.94 & 9.25 & 1006 \\
 & & Active Reaming & 49.15 & 75.76 & 59.62 & 42.47 & 2640 \\
 & & Radiographic Inspection of Reaming & 31.58 & 32.57 & 32.07 & 19.10 & 1050 \\
 & Acetabular Cup Insertion & --- & 61.64 & 17.27 & 26.99 & 15.60 & 521 \\
 & & Cup Hammering & 77.21 & 56.33 & 65.14 & 48.30 & 1564 \\
 & Adjust Cup Orientation & --- & 36.95 & 50.80 & 42.78 & 27.21 & 1132 \\
 & & Radiographic Inspection of Cup Position & 63.93 & 47.67 & 54.62 & 37.57 & 1911 \\
 & Insertion of Liner & --- & 62.15 & 46.53 & 53.22 & 36.25 & 907 \\
\midrule
Femoral Stem Insertion & Prep.\ Entrance Plane for Broaching & --- & 76.60 & 94.70 & 84.69 & 73.45 & 3170 \\
 & & Lowering of the Leg & 72.03 & 37.10 & 48.97 & 32.43 & 965 \\
 & Broaching Femoral Canal & Preparation for Broach Insertion & 80.70 & 85.38 & 82.97 & 70.90 & 1190 \\
 & & Insertion of Increasing Broaches & 42.35 & 25.63 & 31.94 & 19.00 & 788 \\
 & & Insertion of Opener & 88.08 & 90.20 & 89.13 & 80.38 & 1204 \\
 & & Broach Hammering & 69.08 & 89.10 & 77.82 & 63.69 & 4064 \\
 & Insertion of Final Stem Implant & --- & 47.63 & 75.95 & 58.54 & 41.38 & 1110 \\
\midrule
Head Fitting \& Joint Reduction & Insert Artificial Femoral Head & Attach Trial Femoral Head & 0.00 & 0.00 & 0.00 & 0.00 & 127 \\
 & & Attach Final Femoral Head & 54.33 & 45.75 & 49.67 & 33.04 & 247 \\
 & & Leg Length and Offset Measurement & 81.56 & 40.74 & 54.34 & 37.31 & 2204 \\
 & & Choose Femoral Head Size & 46.75 & 66.44 & 54.88 & 37.82 & 867 \\
 & & Trial Joint Reset & 27.11 & 47.20 & 34.44 & 20.80 & 517 \\
 & Final Joint Reset & --- & 82.51 & 42.50 & 56.10 & 38.99 & 5461 \\
\midrule
Wound Closure & Capsule Suture & --- & 69.14 & 75.32 & 72.09 & 56.36 & 5838 \\
 & Wound Suture & --- & 65.97 & 78.21 & 71.57 & 55.73 & 5980 \\
\bottomrule
\end{tabular}}
\end{table}

\section{Full component study on Cholec80}\label{secB}

Table~\ref{tab:cholec80} reports the complete Cholec80 component study, 19 visual encoders and 8 temporal aggregators exchanged one at a time around the reference, together with published fully online methods as reported by their original publications. Section~3.1 of the main paper summarizes the trends. SigLIP2 diverged under the fixed protocol (unnormalized attention pooling) and is reported unchanged.

The trends from THA are confirmed. The encoder decides the outcome, with relaxed accuracy ranging from 45.77\% to 95.44\% across encoders against 93.27\% to 95.53\% across aggregators. DINOv3-L is again the strongest encoder, and GRU and LSTM are essentially tied at the top. No surgical or medical encoder surpasses the best general-purpose one, and the contrast is instructive: SurgeNet-XL is strong on Cholec80 (94.60\%, with Cholec80 in its pretraining data) yet collapses on THA (Table~\ref{tab:tha-full}). Laparoscopy-specific pretraining does not transfer to open orthopedic video, so domain match matters more than surgical specificity. The reference is on par with the strongest published result, DACAT, and above the remaining methods.

\begin{table}[tp]
\centering
\footnotesize
\setlength{\tabcolsep}{4pt}
\renewcommand{\arraystretch}{0.95}
\caption{Results on Cholec80. Top block: published fully online methods as reported (each paper's own protocol, not directly comparable \cite{funke2023metrics,rivoir2024pitfalls}). Remaining blocks: our single-swap study around the reference, official relaxed metrics (10\,s tolerance). $^{a}$: convention not stated; relaxed established via \cite{funke2023metrics} or released code. $^{b}$: 40/8/32 split; unrelaxed accuracy, std over five runs. $^{c}$: trained on 32 videos, 8 for selection.}
\label{tab:cholec80}
\fitwidth{%
\begin{tabular}{llcccc}
\toprule
Method & Details & Accuracy & Precision & Recall & Jaccard \\
\midrule
\multicolumn{6}{l}{\emph{Published fully online methods (as reported)}} \\
SV-RCNet$^{a}$ \cite{jin2018svrcnet} & TMI 2018 & 85.3$\pm$7.3 & 80.7$\pm$7.0 & 83.5$\pm$7.5 & --- \\
TeCNO$^{b}$ \cite{czempiel2020tecno} & MICCAI 2020 & 88.56$\pm$0.27 & 81.64$\pm$0.41 & 85.24$\pm$1.06 & --- \\
TMRNet$^{a}$ \cite{jin2021tmrnet} & TMI 2021 & 90.1$\pm$7.6 & 90.3$\pm$3.3 & 89.5$\pm$5.0 & 79.1$\pm$5.7 \\
Trans-SVNet$^{a}$ \cite{gao2021transsvnet} & IJCARS 2022 & 90.9$\pm$5.8 & 91.4$\pm$6.7 & 89.4$\pm$6.5 & 79.7$\pm$6.8 \\
NETE$^{a}$ \cite{yi2022nete} & ACCV 2022 & 92.0$\pm$5.3 & --- & 87.0$\pm$6.3 & 77.1$\pm$11.5 \\
SAHC$^{a}$ \cite{ding2022sahc} & TMI 2022 & 91.8$\pm$8.1 & 90.3$\pm$6.4 & 90.0$\pm$6.4 & 81.2$\pm$5.5 \\
SKiT \cite{liu2023skit} & ICCV 2023 & 93.4$\pm$5.2 & 90.9 & 91.8 & 82.6 \\
ConvNeXt-LSTM$^{c}$ \cite{rivoir2024pitfalls} & MedIA 2024 & 93.5$\pm$6.5 & --- & --- & 82.9$\pm$10.1 \\
Surgformer \cite{yang2024surgformer} & MICCAI 2024 & 93.4$\pm$6.4 & 91.9$\pm$4.7 & 92.1$\pm$5.8 & 84.1$\pm$8.0 \\
LoViT \cite{liu2025lovit} & MedIA 2025 & 92.4$\pm$6.3 & 89.9$\pm$6.1 & 90.6$\pm$4.4 & 81.2$\pm$9.1 \\
DACAT \cite{yin2025dacat} & ICASSP 2025 & 95.5$\pm$4.3 & 93.6$\pm$4.1 & 93.4$\pm$5.3 & 87.4$\pm$8.1 \\
Reference & DINOv3-L + GRU & 95.44$\pm$4.20 & 93.87 & 92.09 & 86.43 \\
\midrule
\multicolumn{6}{l}{\emph{Visual encoder swap, general purpose (causal GRU fixed)}} \\
DINOv3-L/16 \cite{simeoni2025dinov3} & LVD-1689M web images, self-supervised & 95.44$\pm$4.20 & 93.87 & 92.09 & 86.43 \\
ViT-L/16 \cite{dosovitskiy2021vit} & ImageNet-21k, supervised & 95.21$\pm$3.90 & 91.90 & 92.44 & 85.51 \\
ConvNeXt-V2-L \cite{woo2023convnextv2} & ImageNet-22k, FCMAE & 94.64$\pm$5.11 & 91.91 & 91.14 & 83.99 \\
AIMv2-L/14 \cite{fini2025aimv2} & web images, autoregressive & 94.64$\pm$3.96 & 92.08 & 91.71 & 84.17 \\
MAE ViT-L/16 \cite{he2022mae} & ImageNet-1k, masked autoencoder & 94.07$\pm$4.41 & 90.98 & 91.79 & 83.84 \\
V-JEPA 2 ViT-L \cite{assran2025vjepa2} & web video, self-supervised & 93.32$\pm$6.17 & 91.82 & 90.43 & 83.09 \\
DINOv2-L/14 \cite{oquab2024dinov2} & LVD-142M web images, self-supervised & 93.13$\pm$4.92 & 89.50 & 89.74 & 80.86 \\
I-JEPA ViT-H/14 \cite{assran2023ijepa} & ImageNet, image JEPA & 91.61$\pm$5.26 & 87.97 & 86.74 & 77.49 \\
CLIP ViT-L/14 \cite{radford2021clip} & WIT-400M image-text pairs & 90.60$\pm$10.60 & 88.83 & 89.84 & 80.00 \\
ResNet-50 \cite{he2016resnet} & ImageNet-1k, supervised & 81.31$\pm$15.80 & 80.09 & 74.70 & 59.51 \\
SAM ViT-L \cite{kirillov2023sam} & SA-1B, segmentation & 73.04$\pm$11.52 & 71.19 & 71.33 & 55.02 \\
Hiera-L \cite{ryali2023hiera} & ImageNet-1k, hierarchical MAE & 70.14$\pm$10.80 & 76.29 & 66.38 & 50.61 \\
SigLIP2-L/16 \cite{tschannen2025siglip2} & WebLI image-text pairs & 45.77$\pm$12.25 & 76.13 & 37.52 & 24.63 \\
\multicolumn{6}{l}{\emph{Visual encoder swap, surgical and medical (causal GRU fixed)}} \\
SurgeNet-XL \cite{jaspers2025surgenet} & 4.7M laparoscopic frames, incl.\ Cholec80 & 94.60$\pm$4.99 & 91.95 & 91.74 & 84.41 \\
LemonFM (ConvNeXt-L) \cite{che2026lemon} & surgical video, self-supervised & 93.66$\pm$5.14 & 92.30 & 89.97 & 83.08 \\
EndoViT \cite{batic2024endovit} & Endo700k endoscopy, MAE, incl.\ Cholec80 & 93.49$\pm$6.03 & 90.60 & 91.93 & 83.02 \\
BiomedCLIP ViT-B/16 \cite{zhang2023biomedclip} & PMC-15M biomedical figures & 92.75$\pm$5.64 & 90.55 & 88.96 & 81.42 \\
Endo-FM \cite{wang2023endofm} & endoscopic video, self-supervised & 91.85$\pm$7.02 & 90.49 & 88.02 & 79.79 \\
PeskaVLP (RN50) \cite{yuan2024peskavlp} & surgical lecture videos, vision-language & 82.31$\pm$16.35 & 86.78 & 75.81 & 63.73 \\
\midrule
\multicolumn{6}{l}{\emph{Temporal aggregator swap (DINOv3-L encoder fixed)}} \\
LSTM & recurrent & 95.53$\pm$3.79 & 93.79 & 93.40 & 87.02 \\
GRU & recurrent & 95.44$\pm$4.20 & 93.87 & 92.09 & 86.43 \\
RWKV-6 & linear attention, recurrent & 95.16$\pm$3.85 & 93.10 & 91.80 & 85.47 \\
xLSTM & recurrent, matrix memory & 94.81$\pm$4.59 & 91.92 & 93.35 & 85.68 \\
Mamba & selective state space & 94.70$\pm$4.64 & 92.66 & 93.50 & 86.23 \\
S4D & linear state space & 94.10$\pm$3.97 & 90.76 & 92.85 & 83.59 \\
TCN & dilated temporal convolution & 93.69$\pm$5.37 & 90.51 & 92.62 & 83.52 \\
Transformer & self-attention & 93.27$\pm$7.27 & 90.23 & 90.52 & 82.08 \\
\bottomrule
\end{tabular}}
\end{table}

\section{Full hierarchy sweep}\label{secC}

Table~\ref{tab:hierarchy-full} reports every trained hierarchy-aware configuration. The uncertainty-based loss weighting follows Kendall et al.~\cite{kendall2018multitask}. Table~2 of the main paper shows one representative per family.

\begin{table}[tp]
\centering
\caption{The full hierarchy sweep, conventions as in Table~2 of the main paper. Two-stream fusion rows are warm-started from the baseline specialists and double the trainable parameters.}
\label{tab:hierarchy-full}
\footnotesize
\setlength{\tabcolsep}{4pt}
\renewcommand{\arraystretch}{0.95}
\fitwidth{%
\begin{tabular}{lccccc}
\toprule
Configuration & Phase & $\Delta$ & Element & $\Delta$ & Consistency \\
\midrule
Independent single-level models & 91.11$\pm$9.41 & --- & 70.04$\pm$11.10 & --- & 94.75 \\
\midrule
Shared multitask, equal weighting & 92.24$\pm$9.19 & +1.13 & 68.76$\pm$11.43 & -1.28 & 98.33 \\
Shared multitask, phase-primary & 92.01$\pm$8.73 & +0.90 & 66.00$\pm$10.77 & -4.04 & 98.07 \\
Shared multitask, element-primary & 91.48$\pm$8.97 & +0.37 & 67.49$\pm$10.86 & -2.55 & 98.01 \\
Shared multitask, uncertainty weighting & 91.51$\pm$9.21 & +0.40 & 66.97$\pm$12.08 & -3.07 & 98.55 \\
\midrule
+ consistency, element to phase & 91.83$\pm$8.85 & +0.72 & 67.63$\pm$11.10 & -2.41 & 98.24 \\
+ consistency, phase to element & 92.40$\pm$9.25 & +1.29 & 68.18$\pm$11.66 & -1.86 & 98.10 \\
+ consistency, bidirectional & 92.16$\pm$8.93 & +1.05 & 66.94$\pm$11.09 & -3.10 & 98.35 \\
\midrule
+ internal step head & 92.15$\pm$9.31 & +1.04 & 68.40$\pm$11.27 & -1.64 & 98.51 \\
+ coarse-to-fine cascade & 91.47$\pm$9.42 & +0.36 & 67.01$\pm$11.06 & -3.03 & 98.18 \\
+ violation penalty & 90.93$\pm$9.54 & -0.18 & 68.17$\pm$11.27 & -1.87 & 98.00 \\
+ transition prior & 91.45$\pm$8.99 & +0.34 & 67.44$\pm$10.75 & -2.60 & 98.29 \\
\midrule
Two-stream fusion, equal weighting & 91.64$\pm$9.10 & +0.53 & 69.42$\pm$10.40 & -0.62 & 93.99 \\
Two-stream fusion, phase-primary & 91.53$\pm$9.20 & +0.42 & 68.91$\pm$11.68 & -1.13 & 94.49 \\
Two-stream fusion, element-primary & 91.76$\pm$8.60 & +0.65 & 69.70$\pm$11.40 & -0.34 & 93.06 \\
Two-stream fusion, consistency element to phase & 91.64$\pm$8.83 & +0.53 & 69.23$\pm$10.27 & -0.81 & 94.57 \\
Two-stream fusion, consistency phase to element & 90.88$\pm$8.90 & -0.23 & 69.06$\pm$10.19 & -0.98 & 93.74 \\
Two-stream fusion, consistency bidirectional & 90.11$\pm$10.13 & -1.00 & 70.26$\pm$10.08 & +0.22 & 93.77 \\
Two-stream fusion, internal step head & 91.42$\pm$8.35 & +0.31 & 69.89$\pm$11.14 & -0.15 & 95.13 \\
Two-stream fusion, violation penalty & 91.24$\pm$8.59 & +0.13 & 68.97$\pm$11.69 & -1.07 & 93.15 \\
\midrule
Frozen late fusion, softmaxes (MLP) & 92.11 & +1.00 & 71.10 & +1.06 & 99.29 \\
Frozen late fusion, features (MLP) & 91.94 & +0.83 & 69.41 & -0.63 & 98.17 \\
Frozen late fusion, features (LayerNorm MLP) & 91.84 & +0.73 & 69.75 & -0.29 & 98.01 \\
Frozen late fusion, features (linear probe) & 91.76 & +0.65 & 69.75 & -0.29 & 98.31 \\
Frozen late fusion, softmaxes and features (MLP) & 91.82 & +0.71 & 69.46 & -0.58 & 98.49 \\
\midrule
Gated cross-corrections between the specialists$^\ddagger$ & 91.55 & +0.44 & 69.96 & -0.08 & --- \\\bottomrule
\end{tabular}}
\end{table}

\end{document}